\documentclass{svproc}
\usepackage{url}

\usepackage{graphicx}
\usepackage{booktabs}
\usepackage{amsmath}
\usepackage{xcolor}
\providecommand{\num}[1]{#1}
\providecommand{\percent}{\%}
\providecommand{\second}{s}
\providecommand{\SI}[2]{#1\,#2}

\begin{document}
\mainmatter
\title{Measuring Visitor Attention through Kiosk
Interaction Logs\thanks{This paper has been accepted for publication at ENTER 2027 (Springer). This version is the preprint as submitted for review, before revisions made in response to the reviewers' comments.}}
\titlerunning{Measuring Visitor Attention from Kiosk Logs}
\author{Mark Bugeja\inst{1} \and Matthew Kenely\inst{2} \and Matthew Mangion\inst{2} \and Dylan Seychell\inst{3}}
\authorrunning{M. Bugeja et al.}
\tocauthor{Mark Bugeja, Matthew Kenely, Matthew Mangion, and Dylan Seychell}
\institute{Department of Tourism Management, University of Malta, Msida, Malta\\
\email{mark.bugeja@um.edu.mt}, ORCID 0000-0002-7836-9161
\and
SeyTravel Ltd, Msida, Malta\\
\email{matthew.kenely@seytravel.com}, ORCID 0009-0006-3417-7260\\
\email{matthew.mangion@seytravel.com}, ORCID 0009-0002-6454-531X
\and
Department of Artificial Intelligence, University of Malta, Msida, Malta\\
\email{dylan.seychell@um.edu.mt}, ORCID 0000-0002-2377-9833}
\maketitle
\setcounter{footnote}{0}
\begin{abstract}
Measuring where visitors direct their attention on a work of art usually means eye-tracking or camera-based analytics, approaches that are costly, require recruited participants or biometric capture, and sit uneasily with data-protection expectations in cultural spaces. We ask how much of that insight can instead be recovered from anonymous touch-interaction logs, with no cameras, gaze hardware, or personal data. We deployed an instrumented touch kiosk devoted to a single canvas, Caravaggio's Saint Jerome Writing (1607) at St John's Co-Cathedral, Valletta, across two displays over two days (approximately \num{67000} visitor interactions across \num{1139} sessions). Every zoom and pan records the point of the canvas a visitor chose to enlarge. We aggregate these into an elected-attention map and compare it against curator-selected highlight regions and against computational references of where a viewer would look. Elected attention concentrates on the chiaroscuro-lit torso and the writing hand, largely outside the curated highlights. It tracks a simple bottom-up luminance-contrast reference moderately (CC~$=$~\num{0.46}, NSS~$=$~\num{1.09},
AUC~$=$~\num{0.81}) but a learned gaze model, DeepGaze, only weakly (CC~$=$~\num{0.18}, NSS~$=$~\num{0.44}, AUC~$=$~\num{0.82}). Visitors elect to enlarge the dramatic illuminated body rather than the face the gaze model predicts. A crime-narrative panel drawn from the painting's real 1984 theft is the strongest elective attractor, opened by \SI{60}{\percent} of sessions and
prompting \SI{54}{\percent} to browse the original press clippings, yet that content is sampled rather than read. We frame anonymous interaction logging as a low-cost, non-biometric method for studying elected attention and content engagement in single-object interpretation and its fit with a tightening European regulatory context. 

\end{abstract}
\section{Introduction}
Cultural sites increasingly want to know not just how many visitors come but what draws their attention and how they engage with interpretation. The dominant instruments for the first question (mobile and remote eye-tracking, and camera/computer-vision analytics) are powerful but expensive, typically depend on recruited samples or on capturing biometric data, and raise acute trust and compliance questions when pointed at the visiting public. This paper asks a deliberately modest question. How much of that attentional and engagement insight can be recovered from anonymous
touch-interaction logs alone?

This paper presents an interactive kiosk devoted to a single painting deployed at a UNESCO site, logging only anonymous interaction events. From the zoom/pan stream, we derive a proxy for elected attention, where visitors chose to look closely, and study how it distributes across the canvas, how it relates to curatorial intent and to computational gaze references, and what content visitors prefer.

This paper contributes a privacy-by-design, non-biometric method for measuring elected visual attention and content engagement at a single-artwork kiosk, validated against curator selection, a bottom-up saliency baseline, and a learned gaze model. We also present a content-engagement finding that narrative pull is a strong attractor yet is browsed rather than read (attraction $\neq$ consumption) and an honest treatment of the interaction-session as a unit of analysis in a high-traffic setting. Two questions guide the study. (1) Where does elected visitor attention concentrate, and how well does it align with curator-chosen highlights and with computational models of attention? (2) Which interpretive content is preferred, and does the theft narrative out-draw the art-historical content in reach, depth, and reading?

\section{Background and Related Work}
\subsection{Visual attention and its measurement}
Where people look is not incidental to how they experience a scene. Attention is a selective process that allocates perceptual and cognitive resources to some regions of a scene over others, and, in doing so, it shapes interpretation and subsequent behaviour \cite{carrasco2011visual}. In tourism, this makes visual attention a window onto how experiences are formed rather than merely reported, and it is especially pertinent in cultural and heritage settings, where the artefact carries interpretive weight and the institution has an intention about what the visitor should notice \cite{liu2024eye,chen2025exploring,li2025influence}. The standard instrument for studying it is eye-tracking, which records fixations, dwell times, and scan paths at fine granularity and is well established across marketing, landscape, and heritage research \cite{scott2019review,dupont2017investigating,wang2026tourists}. In museums, it has traced how visitors look at exhibits and even forecast viewing routes \cite{Garbutt02012020,pierdicca2020visual,walker2017}, while computational saliency and salient-region-ranking methods complement it by predicting where the eye is drawn \cite{itti1998model,seychell2018ranking}. Yet eye-tracking carries a standing cost. It requires dedicated hardware, calibration, and supervised sessions, which confine it to small recruited samples, and it is intrusive, as the apparatus and the awareness of being watched can perturb the very behaviour it records \cite{scott2019review}. These constraints sit awkwardly with an operating heritage site, where thousands of visitors pass through daily, cannot be calibrated or instructed, and where interpretation must not be interrupted for the sake of measurement.
\subsection{Interaction as a proxy for attention}
Interaction can approximate attention at a lower cost than eye-tracking. The established example is BubbleView, where users click to deblur regions of a blurred image, with correlated click maps and validated as a scalable, low-cost proxy for gaze \cite{bubbleview}. Other work uses zooming as the signal itself, on the logic that choosing to magnify a region is an act of deliberate attention \cite{zoommaps}. These interaction-derived attention signals are rich enough for downstream analysis \cite{wang2024salchartqa}. Existing attention measurement methods typically use intrusive hardware or interaction proxies with recruited participants, controlled stimuli, and imposed tasks in a laboratory or crowdsourcing platform \cite{chang2026tellme,wang2024salchartqa,wang2026tourists}. What is largely absent is spontaneous attention, namely what real visitors, unrecruited and untasked, choose to look at when left alone with an actual artwork, captured unobtrusively and at a scale of thousands rather than dozens. An instrumented interpretation kiosk can close this gap by logging visitors' gestures on a high-resolution reproduction of the painting, capturing elected visual attention in the wild and allowing it to be set against the attention the curators intended.
\subsection{In-gallery interaction logs as a privacy-preserving attention proxy}
Touchscreen kiosks in museums have been studied primarily for interaction design and engagement, with logfile analysis being an established method \cite{Hornecker}. In parallel, human-computer interaction (HCI) has validated discrete interaction as an attention proxy. Click-based moving-window interfaces \cite{bubbleview} and pinch-zoom on images \cite{turkeyes} \cite{zoommaps} approximate eye-fixation and image-importance maps. These proxies, however, are crowdsourced and lab-adjacent, positioned as substitutes for eye-tracking. None is deployed in-gallery, set against curatorial intent, or framed around privacy. Our contribution transfers the proxy into an authentic cultural setting and couples it to a curatorial reference and to computational gaze references. This in-gallery framing brings privacy to the fore. Privacy in tourism ICT is an active concern \cite{tussyadiah2019}, and privacy-preserving personalisation has been proposed for cultural-heritage applications \cite{kavvetsos2021}. Commercial "GDPR-compliant, no facial recognition" visitor analytics is now common. Yet the academic framing of anonymous interaction logging as a deliberate non-biometric choice for attention measurement remains largely unoccupied. We are mindful of the regulation itself. The GDPR treats biometric data as special-category only when used to uniquely identify a person (Art.~9) \cite{gdpr}, and the EU AI Act's prohibitions on emotion recognition and real-time remote biometric identification are scoped to workplaces and education, and to law enforcement, respectively (not a blanket ban on museum analytics), while deployers carry Art.~50 transparency duties \cite{aiact}. Our motivation is therefore data-minimisation and trust. The method generates no personal data, and so sidesteps these burdens by design.
\section{Technology and Deployment}
\subsection{The Painting}
\begin{figure}[t]
\centering
\includegraphics[width=0.9\textwidth]{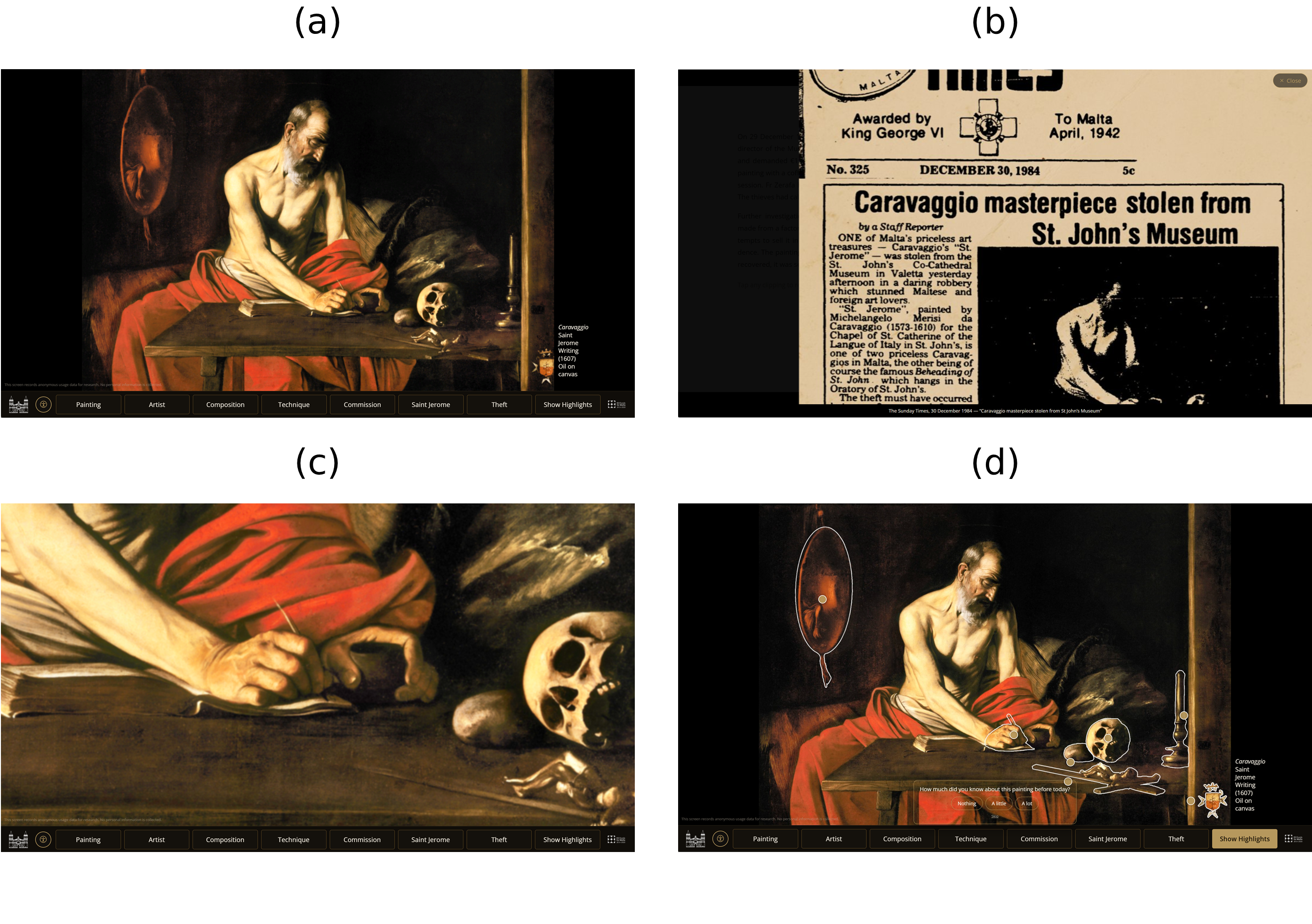}
\caption{(a) Main Kiosk Screen, the bottom of the screen contains the buttons for various sections of the application, (b) Zoomed article that came out during the theft of the St Jerome, (c) Zoomed section of the St Jerome Painting, (d) Highlight screen showing curator-curated interesting features in the painting}
\label{fig:kiosk}
\end{figure}

The kiosk depicts Saint Jerome Writing (c.\ 1607), painted by Caravaggio, widely regarded as the master of the chiaroscuro style, during his Maltese period. It is one of only two works by the artist in Malta, and hangs in the dedicated Caravaggio Wing of St John's Co-Cathedral in Valletta, a UNESCO World Heritage site, which draws thousands of visitors a day (Fig.~\ref{fig:kiosk}). The painting also carries a dramatic biography of its own. It was cut from its frame and stolen from the cathedral in 1984, and recovered in 1987 (Sec.~\ref{sec:rq2}).
\subsection{The kiosk}
The kiosk presents a high-resolution reproduction of the painting that visitors pinch/zoom/pan, eight interpretive panels (painting, artist, composition, technique, commission, Saint Jerome, theft, and a curator-authored highlights overlay marking seven details), deep links to sub-panels, accessibility options, and a one-question micro-survey. It logs anonymous interaction events only, with no personal data, imagery, or gaze. Each event carries a random session id, a screen id, an action, and (where relevant) a value. Every \texttt{zoom} and \texttt{pan} records the on-canvas point the visitor centred and the magnification, as $(x,y)$ in per cent of the canvas (top-left origin), the signal underlying our attention map. Dwell is logged explicitly in milliseconds on panel close. Reading completion is logged when a panel's text is scrolled to its end. The kiosk runs on two displays, one on each side of the painting in the Caravaggio Wing. For this study, validation data were collected over two days across the two displays, yielding approximately \num{67000} visitor interactions (\num{69566} logged events, including automatic session-boundary markers) across \num{1139} sessions in four daily log files. Given the cathedral's very high footfall, two days suffice for a data-rich in-situ corpus. We frame it as a validation deployment rather than a longitudinal study.
\subsection{Computational references}
To interpret elected attention we compare it against two low-cost references of where a viewer would look. The first is a bottom-up luminance-contrast baseline. The magnitude of the painting's spatial luminance gradient, marking regions of strong pictorial contrast independent of semantic content. The second is a recent learned free-viewing gaze model, DeepGaze~MSDB \cite{kummerer2025msdb}, which predicts a fixation-density map from pretrained CLIP and DINOv2 features and is directly comparable to our elected-attention map. We run it with averaged (dataset-agnostic) parameters and a uniform centre-bias prior, so no photographic centre-tendency learned from natural-image eye-tracking is imposed on the artwork.\footnote{DeepGaze is trained on natural-image eye-tracking, so on a Baroque canvas it is an informed reference, not ground truth. Modelling details (weights, input scale, the \texttt{pixel\_per\_dva} setting) are given in Sec.~\ref{sec:methods-impl}.} Neither reference requires site instrumentation or recruited viewers.
\section{Methods}
The unit of analysis is the interaction session, a continuous-use episode
bounded by \SI{60}{\second} of inactivity. We reconstruct sessions from the session-boundary events. We are explicit that a session is a proxy for a visit-episode, not a person. In light traffic it approximates one party, but under queueing it can concatenate successive visitors. We therefore report sessions/episodes, make no per-capita claims, and prefer medians. Because the kiosk segmented at a fixed \SI{60}{\second} idle timeout and did not log shorter inactivity gaps, sessions cannot be re-segmented at a tighter threshold post hoc. The \SI{60}{\second} boundary is a fixed property of the instrument, and we treat the session as a visit-episode throughout.
We parse the (double-encoded) zoom/pan payloads, map each $(x,y)$ to canvas pixels, and build a Gaussian-smoothed density on a common $100\times100$ grid, the elected-attention map. Zoom and pan are pooled, and each point counts once (raw, unweighted). We report the share of sessions contributing any zoom/pan (the measure sees only visitors who chose to magnify), and treat a denser, complementary signal, taps on the seven curated hotspots, as a second elected-attention measure. Highlight hotspots are tappable only while the highlights overlay is on and open an information panel. A tap is therefore a discrete selection that never co-occurs with a zoom/pan gesture, giving two independent expressions of interest.

We overlay the attention map on the seven curator-selected highlight regions and report, per region, its share of canvas area versus its share of elected-attention mass. Against each reference, we report standard saliency-benchmark metrics. These are linear correlation (CC), similarity (SIM), and KL-divergence on the matched densities, and, treating touch points as fixations, Normalised Scanpath Saliency (NSS) and ROC-AUC. We also report a divergence map (elected minus reference) that localises interest-driven looking. 

Content preference uses panel opens, explicit dwell, elective drill-down (opening sub-content), and reading completion (scroll-to-end). To separate engagement from mere text length, we normalise dwell by per-panel word count (obtained from the kiosk content). The micro-survey asks one of three questions per session (prior knowledge, enjoyment, or ease), is reported with response/skip/ignore rates, and
is used to segment attention and content behaviour by prior knowledge.

\label{sec:methods-impl}
DeepGaze~MSDB is run with averaged (out-of-domain) parameters on the painting resized to a 1024\,px long side, and the luminance-contrast reference is the Sobel-gradient magnitude of the luma image; all maps are normalised to a common $100\times100$ grid before comparison. 

\section{Results}

\subsection{Data quality and corpus}

Approximately \num{67000} visitor interactions across \num{1139} sessions on two displays (four daily log files), cleanly parsed with no malformed lines. \SI{96.7}{\percent} of sessions open at least one panel. Bounce (no panel opened) is \SI{3.3}{\percent}. Median session duration, from summed panel dwell (robust to the clock fault), is $\approx$\SI{5.7}{min} (IQR \num{2.8}--\num{10.9}), median six panels per session. The two displays are behaviourally near-identical (share of sessions zooming, \SI{11.0}{\percent} left vs.\ \SI{12.1}{\percent} right), justifying pooling. Their traffic difference is largely a coverage artifact and is treated as future work rather than a placement finding. 

\subsection{RQ1. Elected attention, curation, and computational references} 

\begin{figure}[t]
\centering
\includegraphics[width=\textwidth]{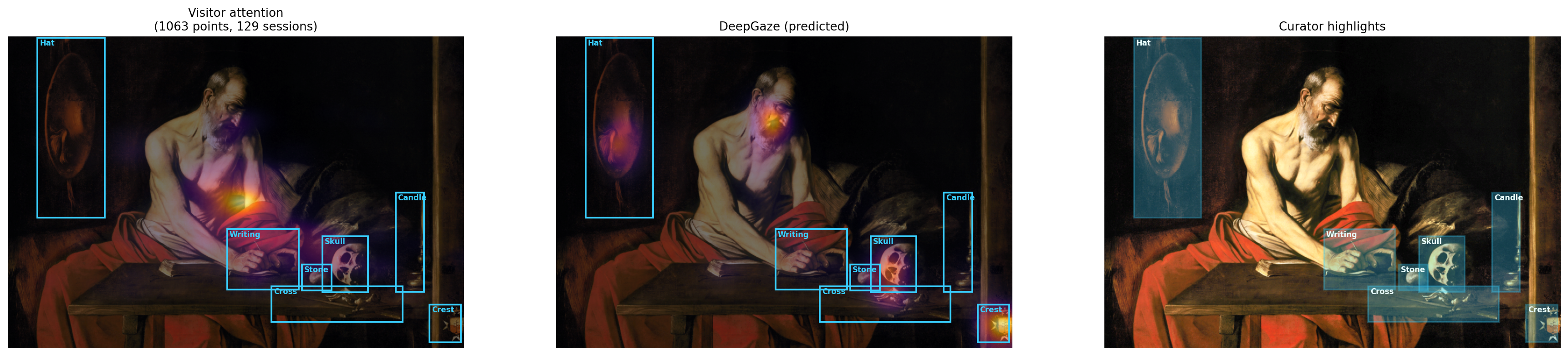}
\caption{Elected-attention map (left) and the DeepGaze reference (centre) over the canvas, with the seven curator-selected highlight regions. Curator highlights alone (right). Elected attention concentrates on the lit torso and writing hand, largely outside the curated boxes. DeepGaze concentrates on the face.}
\label{fig:attn}
\end{figure}

Only \SI{11.3}{\percent} of sessions (\num{129}) contribute any zoom/pan (\num{1063} points). \SI{88.7}{\percent} contribute none. This is the method's defining bias (it sees only visitors who elect to magnify), and we state it up front. The elected-attention map (Fig.~\ref{fig:attn}) concentrates on the chiaroscuro-lit torso and the writing hand. 

The seven curated regions together cover \SI{20}{\percent} of the canvas yet capture only \SI{22.7}{\percent} of elected-attention mass, barely above area, so attention is not preferentially inside the curated set as a whole. That aggregate, however, hides a sharp split. Attention piles onto two or three regions and abandons the rest. The writing hand draws \num{4.3}$\times$ its area
share (inspected by \num{53} of \num{129} zooming sessions) and the skull \num{3.2}$\times$ (\num{27} sessions), with the stone also above chance (\num{2.9}$\times$). The hat, cross, candle and crest all fall at or below chance (Table~\ref{tab:regions}). Spontaneous attention is thus highly selective, just selective about the narrative focal points rather than the full iconographic
programme.

\begin{table}[t]
\centering
\caption{Per curated region, share of canvas area vs.\ share of elected-attention mass (touch), the enrichment ratio (mass share / area share), and the number of zooming sessions whose points fall in the region.}
\label{tab:regions}
\begin{tabular}{lrrrr}
\toprule
Region & Area\,\% & Touch\,\% & Enrich ($\times$area) & Sessions \\
\midrule
Writing (hand) & 3.2 & 13.6 & 4.26 & 53\\
Skull          & 1.8 &  5.7 & 3.16 & 27\\
Stone          & 0.6 &  1.6 & 2.85 & 10\\
Candle         & 1.9 &  0.9 & 0.48 &  4\\
Cross          & 3.5 &  0.9 & 0.25 &  3\\
Hat            & 8.7 &  0.6 & 0.07 &  4\\
Crest          & 0.8 &  0.1 & 0.11 &  0\\
\bottomrule
\end{tabular}
\end{table}

\begin{figure}[ht]
\centering
\includegraphics[width=0.9\textwidth]{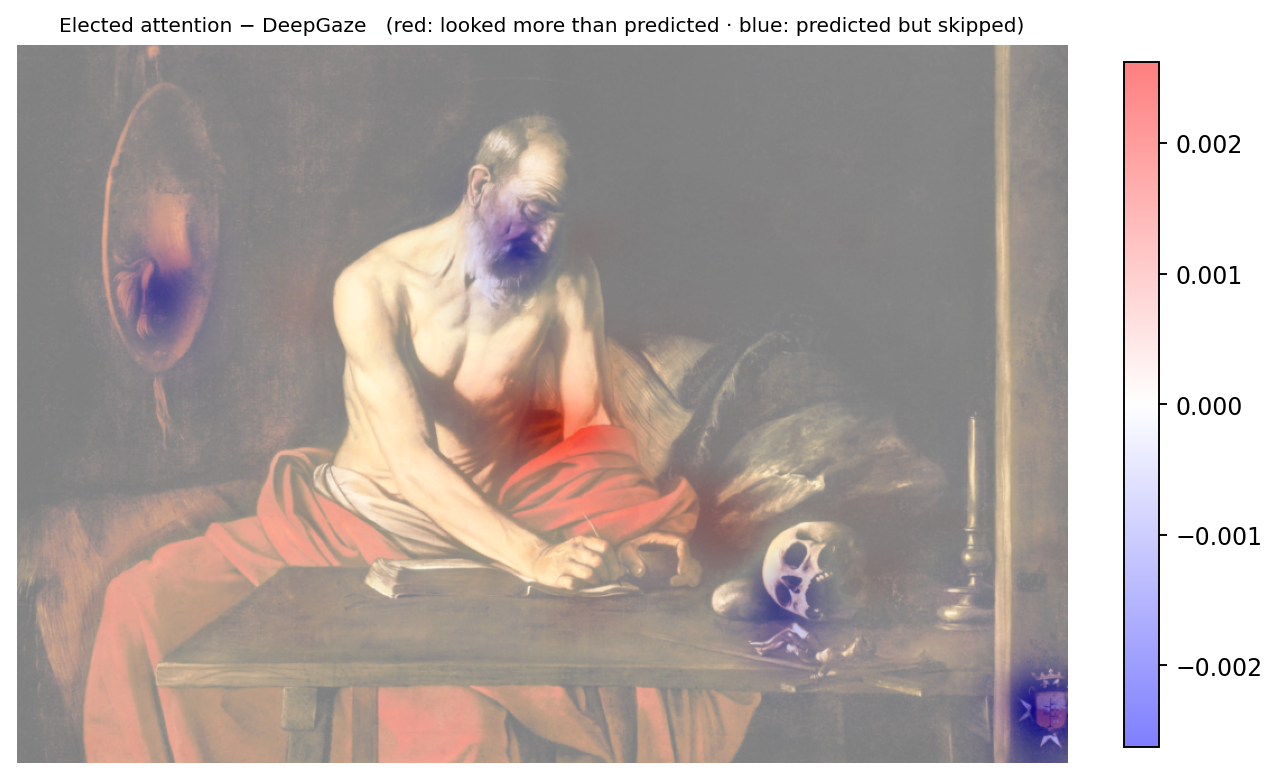}
\caption{Divergence (elected attention minus DeepGaze). Red, elected $>$ predicted (interest-driven, e.g.\ the lit torso and writing hand). Blue, predicted $>$ elected (e.g.\ the face and crest, predicted but skipped).}
\label{fig:div}
\end{figure}

Against a bottom-up luminance-contrast baseline, elected attention agrees moderately (CC~$=$~\num{0.46}, NSS~$=$~\num{1.09}, AUC~$=$~\num{0.81}). Against the learned gaze model DeepGaze it agrees only weakly (CC~$=$~\num{0.18}, NSS~$=$~\num{0.44}, AUC~$=$~\num{0.82}). Both references separate elected touches from random locations well above chance (AUC~$\approx$~\num{0.81}), so the touch
signal is real. But the discriminating metrics (CC, NSS) show that a simpler contrast model predicts elected attention better than a sophisticated gaze model does. The reason is legible in the divergence map (Fig.~\ref{fig:div}). Visitors elect to enlarge the brightly lit torso and the writing hand (where contrast is high), while DeepGaze concentrates its mass on the saint's face, which visitors largely skip. Elected magnification tracks pictorial drama, not the semantic face-preference a modern gaze model encodes. 

\begin{figure}[t]
\centering
\includegraphics[width=0.9\textwidth]{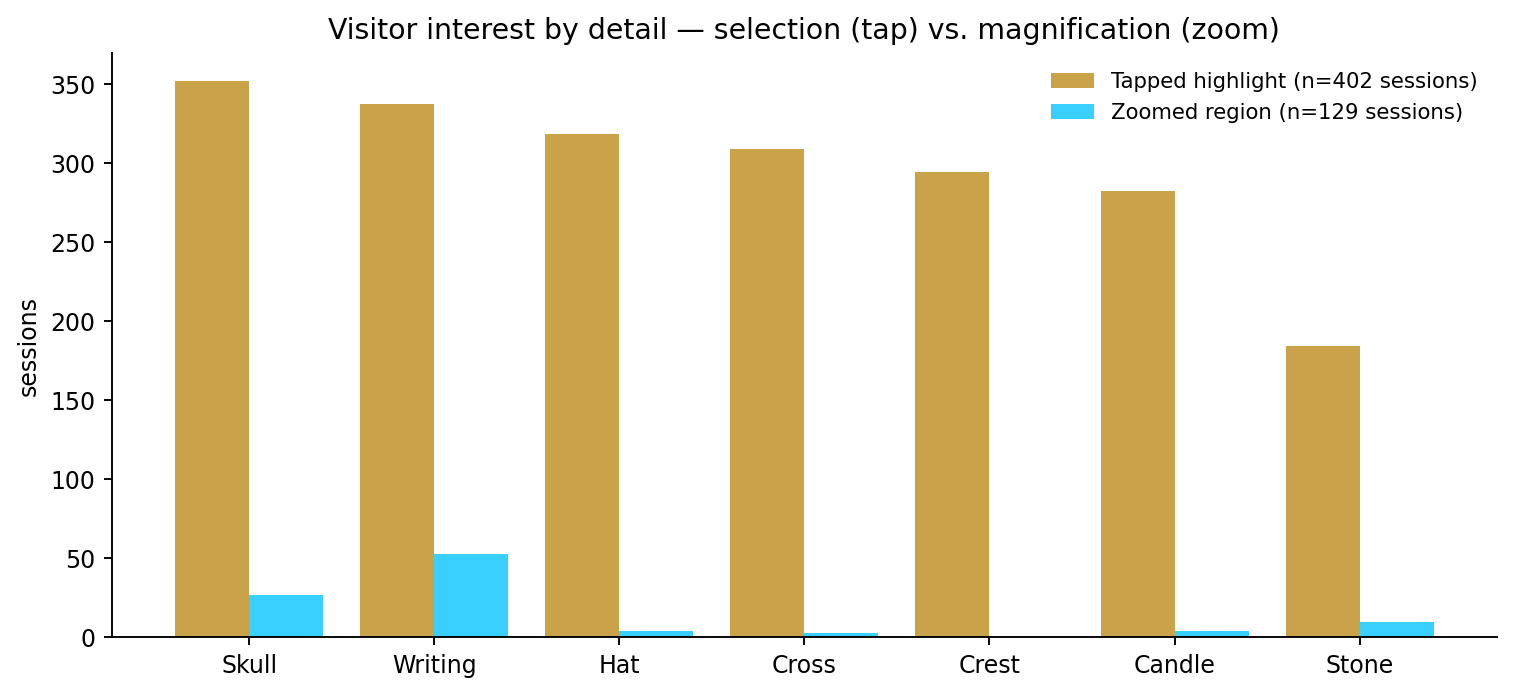}
\caption{Visitor interest by detail, guided selection (taps on the highlight hotspots, \num{402} sessions) versus spontaneous magnification (zoom, \num{129} sessions). Guided attention is broad and even. Spontaneous attention collapses onto the writing hand and skull.}
\label{fig:hotspots}
\end{figure}

The hotspot-tap signal tells a complementary story (Fig.~\ref{fig:hotspots}). When visitors are guided (handed seven tappable highlights), they sample nearly all of them fairly evenly (\num{402} sessions tapped at least one, per-detail counts range only from \num{184} to \num{352}). When they explore unprompted (choosing what to magnify), they collapse onto the writing hand and skull and ignore the rest. Guided attention is broad and even. Spontaneous attention is narrow and narrative-driven. (Hotspot taps partly index overlay engagement, once the dots appear they invite completionist tapping, which is precisely why they flatten, and why the contrast with elective zooming is the point.) Because a pinch-zoom naturally begins near screen-centre, the central region is structurally advantaged. Elected attention there runs \num{5.0}$\times$ its area share, against \num{1.4}$\times$ for DeepGaze. We therefore treat the absolute map as centre-biased by construction and rest the substantive claims on the relative ranking among off-centre details, where, tellingly, the strongest hotspots (hand, skull) lie below and right of centre, i.e.\ against the centre bias rather than because of it. 

We read curation and spontaneous attention as complementary. Curators marked subtle iconographic details that are easy to miss, while spontaneous attention flows to the unmissable dramatic light, so the highlight overlay adds most value precisely where spontaneous attention is lowest.

\subsection{RQ2. Content preference and narrative pull}
\label{sec:rq2}
The crime-narrative (theft) panel is the strongest elective attractor. It is opened by \SI{60}{\percent} of all sessions and commands the most total visitor time of any content panel. Of visitors who reach it, \SI{54}{\percent} choose to open at least one of the six original press clippings (mean $\approx$\num{2.4} clippings), against $\le$\SI{13}{\percent} elective deepening on any
art-historical panel. Read completion of the theft panel ($\approx$\SI{65}{\percent}) matches the primary painting panel and exceeds all other art-historical content
(Table~\ref{tab:content}).

Crucially, this engagement is not a text-length artifact. The theft panel body is among the shortest (\num{147} words). But the clippings themselves total $\approx$\num{2195} words, and here consumption is shallow. The median clipping is viewed for $\approx$\SI{17.5}{\second}, a browsing/glancing pace ($\approx$\SI{61}{\percent} of opens are clear glances), with only a small
careful-reading minority. The finding is thus attraction $\neq$ consumption. The crime narrative pulls people in and gets opened far more than any other content, but its archival presentation (dense scans of 1980s newsprint on a touch screen) yields sampling, not reading, an actionable interpretation-design result.

The in-session micro-survey lets us segment by self-reported prior knowledge of the painting (\num{91} answered, \num{66} ``nothing'', \num{15} ``a little'', \num{10} ``a lot''). Narrative pull is stronger for novices. \SI{62}{\percent} of ``nothing'' respondents opened the theft panel, versus \SI{40}{\percent} of ``a lot'' respondents, while elective zooming ran slightly higher among the more knowledgeable (\SI{20}{\percent} vs.\ \SI{15}{\percent}). Cell counts are small (especially ``a lot'', $n=10$), so we report this as a suggestive moderator rather than a significance test. The crime narrative appears to function as an accessible entry point for those with least prior knowledge. 

\begin{table}[t]
\centering
\caption{Per-panel engagement (opens, elective deepening, read completion,
median dwell). Word counts from the kiosk content.}
\label{tab:content}
\begin{tabular}{lrrrr}
\toprule
Panel & Words & Deepening\,\% & Completion\,\% & Median dwell\,(s)\\
\midrule
Theft        & 147 & 54.4 & 64.8 & 45.0\\
Painting     & 134 &  7.5 & 65.4 & 17.7\\
Artist       & 342 &  0.0 & 50.2 & 36.1\\
Composition  & 369 &  5.1 & 39.3 & 26.5\\
Technique    & 133 & 13.0 & 41.9 &  7.4\\
Commission   & 284 &  0.0 & 27.9 &  7.3\\
St Jerome    & 482 &  2.5 & 26.2 & 15.9\\
\bottomrule
\end{tabular}
\end{table}

\section{Discussion}
Anonymous touch logs recover a real, interpretable attention signal. It separates elected touches from random locations well above chance yet diverges systematically from a learned gaze model toward deliberate, contrast-driven looking. Because it captures elected inspection rather than involuntary fixation, it is a distinct construct, not a degraded eye-tracker, which is precisely why it is worth having where cameras are unwelcome. That a simple luminance-contrast model predicts elected attention better than a face/semantics-aware gaze model is itself a finding. When visitors choose what to enlarge on a chiaroscuro canvas, they go to the illuminated, high-contrast passages the painter used to direct the eye, not to the face a general gaze model expects. Elected magnification may index compositional drama more than social salience.  The overlay's value is highest where spontaneous attention is lowest. The data can tell curators which marked details actually draw elective inspection (hand, skull) and which do not (hat, crest), and that guiding visitors broadens attention across the iconographic programme they would otherwise skip. The theft story is the strongest draw but is browsed, not read, suggesting that authentic source material needs interpretive scaffolding (transcription, framing) to convert attraction into engagement, and it draws novices most. Four practical implications follow. First, curators can treat the highlight overlay as complementary to spontaneous looking rather than as a summary of it. The data show visitors gravitate to the dramatic, high-contrast passages on their own, so the overlay earns its keep by marking the subtle iconographic details visitors otherwise skip (hat, cross, crest). Second, narrative content is a powerful attractor but not automatically a vehicle for reading. The theft panel drew the most sessions, yet its archival clippings were sampled, not read, so sites that want narrative to convert into engagement should scaffold source material (transcription, framing, sequencing) rather than present raw scans. Third, sites that cannot, or will not, deploy cameras still obtain a usable attention signal. An ordinary interpretation kiosk, already present in many galleries, doubles as an unobtrusive instrument at negligible marginal cost. Fourth, and at the policy level, data-minimisation is a viable alternative to ``GDPR-compliant cameras,'' not a weaker version of the same product. Because the method captures no personal data, it sidesteps the special-category and transparency obligations that attach to biometric or facial analytics by design rather than by mitigation, and it measures a different, legitimate construct (elected attention) rather than a degraded approximation of gaze.

\section{Conclusion and Future Work}
\label{sec:future}
Anonymous touch-interaction logs offer a low-cost, privacy-by-design, non-biometric way to study elected visitor attention and content engagement at a single-artwork kiosk. In a real deployment, they revealed that spontaneous attention departs from a learned gaze model, tracking pictorial contrast and the dramatic focal body rather than the face, and only partly overlaps curatorial selection. However, the attention map rests on the 11.3\% of sessions that magnified, and is blind to free viewing and biased toward small/subtle details, and toward screen-centre by the geometry of pinch-zoom. Furthermore, the unit is an episode, not a person, meaning that heavy-traffic sessions may merge visitors, and we make no individual-level claims. Additionally, a data-rich validation deployment was conducted, with one object, one site, and two days. The method is the transferable contribution, not the single case. It is also worth noting that the gaze model is trained on natural-image eye-tracking, making the gaze reference out-of-distribution for a Baroque painting. It is therefore an informed reference, rather than ground truth. The same logs support navigation-flow, drop-off and accessibility-demand analyses, which we report separately. Future work includes a small screen-based gaze pilot to further validate the proxy, the idle-threshold sensitivity and visitor-typology (clustering) analyses, and replication across objects and sites.

\paragraph{Declaration on the use of generative AI.} During the preparation of this work the authors used Claude (Anthropic; Opus 4.8 and Opus 5.5) for English language editing, for help in writing and checking the analysis scripts, and for drafting support on parts of the text. The authors reviewed and edited all output, verified the analyses against the raw interaction logs, and take full responsibility for the content of the publication.

\bibliographystyle{spmpsci}
\bibliography{references}
\end{document}